\documentclass[letterpaper]{article}
\usepackage[preprint]{aaai2027}
\usepackage[hyphens]{url}
\usepackage{graphicx}
\usepackage{natbib}
\usepackage{caption}
\usepackage{amsmath}
\usepackage{amssymb}
\usepackage{bm}
\usepackage{booktabs}
\usepackage{multirow}
\usepackage{algorithm}
\usepackage{algorithmic}

\newcommand{\methodname}{S\textsuperscript{3}C-GS}

\title{\methodname{}: Shadow-Coded Solar Self-Calibration for\\
Relightable Gaussian Splatting of Multi-Time UAV Scenes}

\author{Kang Du\textsuperscript{\rm 1}, Teng Yan\textsuperscript{\rm 1}, Chaozheng Guo\textsuperscript{\rm 2}, Junpeng Xia\textsuperscript{\rm 2},\\
Yihan Liu\textsuperscript{\rm 1}, Zhe Xin\textsuperscript{\rm 2}, Bingzhuo Zhong\textsuperscript{\rm 1}, Zeyu Wang\textsuperscript{\rm 1,3}}
\affiliations{
\textsuperscript{\rm 1}The Hong Kong University of Science and Technology (Guangzhou)\\
\textsuperscript{\rm 2}Meituan\\
\textsuperscript{\rm 3}The Hong Kong University of Science and Technology\\
\{kdu800, tyan497, yliu135\}@connect.hkust-gz.edu.cn\\
\{guochaozheng, xiajunpeng, xinzhe\}@meituan.com\\
bingzhuoz@hkust-gz.edu.cn, zeyuwang@ust.hk
}

\begin{document}
\maketitle

\begin{abstract}
Drones routinely survey the same area at different times of day.
We aim to reconstruct such a scene once and re-render it at any time within the captured span, with cast shadows that follow the sun.
This requires an albedo with minimal cast-shadow contamination and a sun direction determined by time rather than fitted to the pixels: methods that absorb changing light into a flexible sky or a per-image appearance code can reproduce the inputs while leaving the sun non-physical, so relighting to a new time can fail.
Our key idea is that this variation is itself the signal: because a surface keeps one albedo across flights, factoring out its time-invariant contribution leaves a shadow trace that reveals the sun through its motion over time.
Matching this trace to the shadows predicted by the geometry recovers a time-indexed solar trajectory without GPS or provided sun-direction metadata, while a fit-quality diagnostic flags potentially unreliable calibrations.
S\textsuperscript{3}C-GS then fixes this sun and uses 2D Gaussian Splatting to jointly recover geometry, materials, and per-session lighting.
On a synthetic multi-time benchmark we build with ground-truth materials and lighting and on real UAV scenes, S\textsuperscript{3}C-GS recovers accurate solar directions and relights fully unseen times, where the timestamp determines the physical solar direction and non-solar illumination is interpolated from temporally adjacent observations, outperforming the evaluated baselines on decomposition and timestamp-conditioned relighting.
\end{abstract}

\begin{figure*}[t]
\centering
\includegraphics[width=0.98\textwidth]{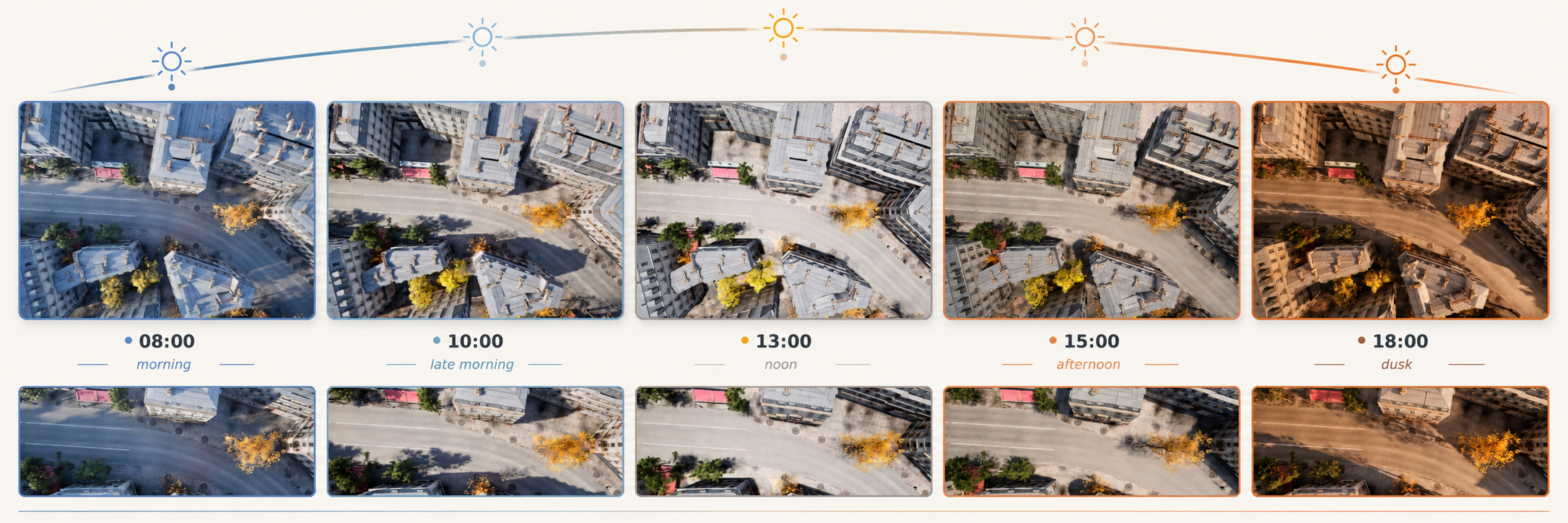}
\caption{Continuous time-of-day relighting from 08:00 to 18:00 under a calibrated solar trajectory. Geometry, materials, and viewpoint remain fixed; registered crops show changes in cast-shadow direction and length.}
\label{fig:teaser}
\end{figure*}

\section{Introduction}
\label{sec:intro}

Low-altitude uncrewed aerial vehicle (UAV) imaging is widely used for surveying, inspection, and mapping, with platforms repeatedly capturing the same area across days and times of day.
Time of day is a major source of outdoor appearance variation: it changes solar direction, cast-shadow geometry, and the color and intensity of ambient illumination.
Rendering the scene at any queried time within the captured span, not only at the observed times, would avoid re-flying the site under every solar condition, which is impractical on demand~\cite{uavlight2025}.
We therefore reconstruct the scene and render it at unobserved times of day under the queried sun.

A physically consistent time-of-day generator for a static scene has two requirements. First, the recovered material, especially its albedo, should not encode cast shadows. Second, a queried time should determine an explicit solar direction rather than an unconstrained appearance code.

Existing methods address only parts of this problem. In-the-wild reconstruction encodes lighting in a per-image appearance variable, providing neither reusable explicit illumination nor time-conditioned solar control~\cite{martin2021nerf,xu2024wild,zhang2024gaussianwild,NEURIPS2024_bb11f79a}.
Relightable inverse rendering (IR) methods~\cite{kaleta2025lumigauss,bai2025gare,rosgs2025,rudnev2022nerf} recover explicit illumination and materials, but treat each session's lighting independently rather than tying it to one shared, time-indexed sun; the material--lighting ambiguity can then leave cast-shadow residuals in the albedo.
Satellite methods obtain physical solar directions from acquisition metadata unavailable in our setting~\cite{mari2022satnerf,mari2023multidate}, while single-epoch aerial IR recovers albedo without supporting time-conditioned solar control~\cite{song2024aerialalbedo}.

\begin{figure}[t]
\centering
\includegraphics[width=\linewidth]{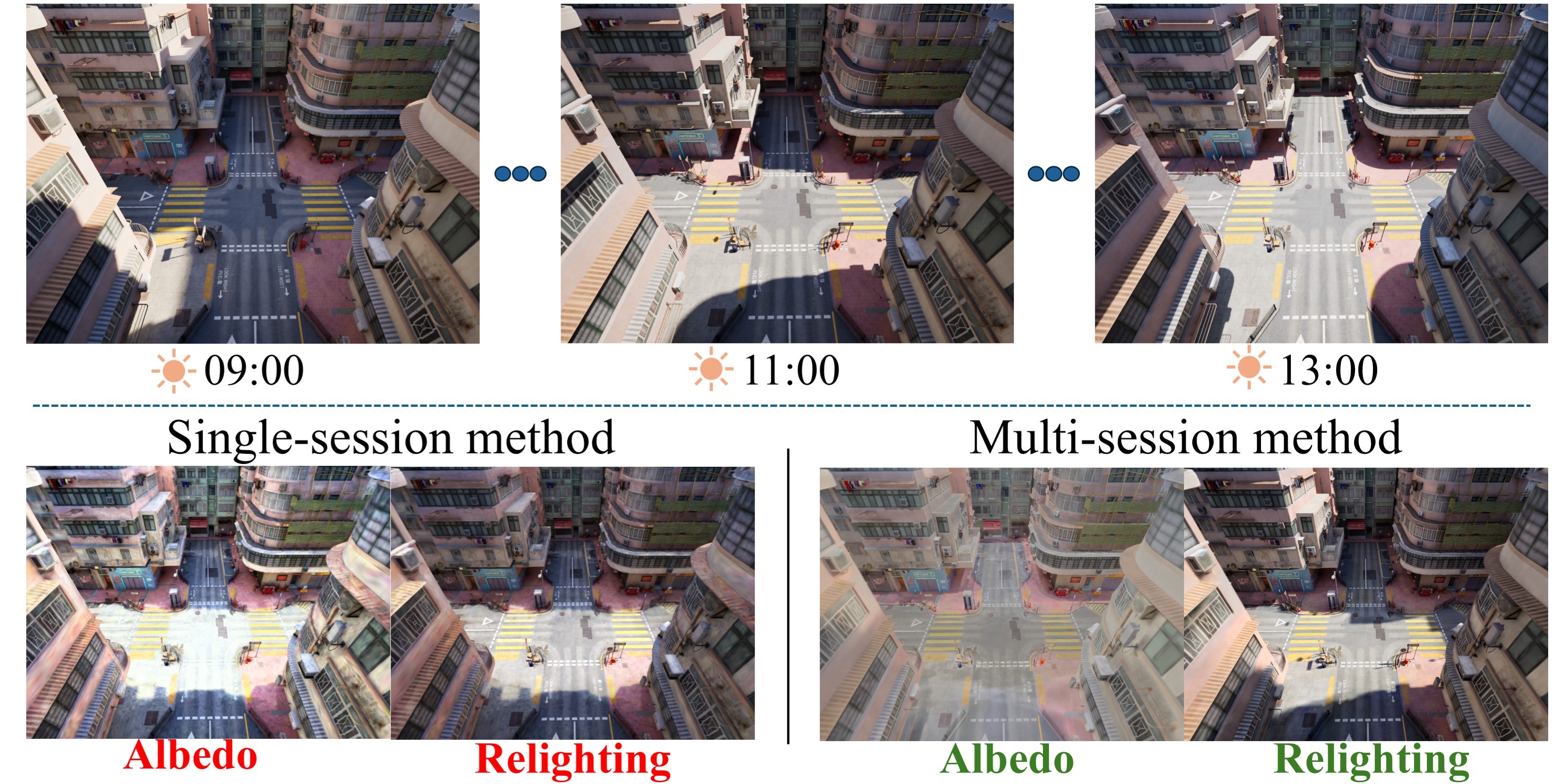}
\caption{Multi-session observations separate albedo from moving shadows. A single-session method may bake shadows into albedo, leaving residuals after relighting. Our shared albedo reduces this contamination and supports shadows induced by the queried sun.}
\label{fig:diagnosis}
\end{figure}

Multi-view observations constrain geometry and visibility, while repeated observations across sessions reveal how the same surfaces change between lit and shadowed states. Explaining these changes with one shared albedo reduces shadow contamination (Figure~\ref{fig:diagnosis}). Conditioned on static geometry, their temporal profiles constrain a timestamp-indexed solar trajectory.

\methodname{} represents the scene with 2D Gaussian Splatting~\cite{Huang2DGS2024} and follows an estimate-then-fix design. It first estimates a timestamp-constrained solar trajectory and then decomposes the scene while holding that trajectory fixed.
Without GPS or provided sun directions, temporal centering removes each point's session-invariant albedo scale, and the remaining intensity profile is matched to geometry-derived shadow codes at the capture timestamps.
The method reports low confidence when temporal shadow variation is insufficient for reliable calibration. It then jointly recovers geometry, materials, and a per-session sky under a physically constrained renderer. At a queried time of day, the calibrated trajectory determines the solar direction and the corresponding cast shadows.

We validate \methodname{} on a synthetic multi-time benchmark we build with per-pixel ground-truth albedo, normals, depth, and sun directions, and on real UAVLight scenes~\cite{uavlight2025} (Table~\ref{tab:uav_nvs}).
It recovers accurate physical solar directions, outperforms the evaluated baselines on decomposition and relighting, and performs novel-time relighting of fully held-out sessions, given the target camera poses and without observing any target pixel: the queried timestamp determines the physical solar direction, while non-solar illumination is interpolated from temporally adjacent observations.
It further re-renders a scene continuously across the day, with cast shadows that follow the queried sun (Figure~\ref{fig:teaser}).

\noindent Our main contributions are summarized as follows:
\begin{itemize}
\item We introduce \methodname{}, a relightable reconstruction method that recasts time-of-day variation in repeated UAV capture as a natural solar light stage, so that a queried timestamp determines the physical sun and the scene can be relit at any time of day within the captured span.
\item We introduce a shadow-coded solar self-calibration that recovers per-session sun directions from albedo-invariant temporal profiles, reconstructed geometry, and timestamps, without GPS or provided sun-direction metadata.
\item We build a multi-session synthetic benchmark with per-pixel ground-truth albedo, normals, depth, and sun directions for evaluating decomposition, solar-direction accuracy, and unseen-time relighting.
\end{itemize}

\section{Related Work}
\label{sec:related}
\noindent\textbf{Relightable reconstruction with free per-capture lighting.}
Relightable Gaussian, NeRF, and inverse-rendering methods recover materials and explicit illumination from varying captures~\cite{rudnev2022nerf,du2024gs,R3DG2023,liang2024gs,fei2024vminer,kaleta2025lumigauss,gardner2024sky,bai2025gare,zhang2025surgs,rosgs2025,recap2025,r3gw2026,jin2023tensoir,gaussianshader2024}, including outdoor variants that recover high-dynamic-range (HDR) lighting with explicitly ray-traced cast shadows~\cite{wang2023neural}. In-the-wild view synthesis instead absorbs illumination into per-image appearance codes~\cite{martin2021nerf,chen2022hallucinated,xu2024wild,zhang2024gaussianwild,NEURIPS2024_bb11f79a,p2gs2026}. Their capture lighting is typically independent or unstructured, and their solar direction is either optimized freely or absent rather than tied to physical time. Diffusion-prior relighting~\cite{neuralgaffer2024,diffusionrenderer2025,conf/siggraph/0005DGHHLYH24} synthesizes convincing appearance without an explicit scene model and likewise exposes no queryable sun. We target repeated timestamped captures: one albedo is shared across sessions, while all session suns are constrained to a recovered trajectory.

\begin{figure*}[t]
\centering
\includegraphics[width=\linewidth]{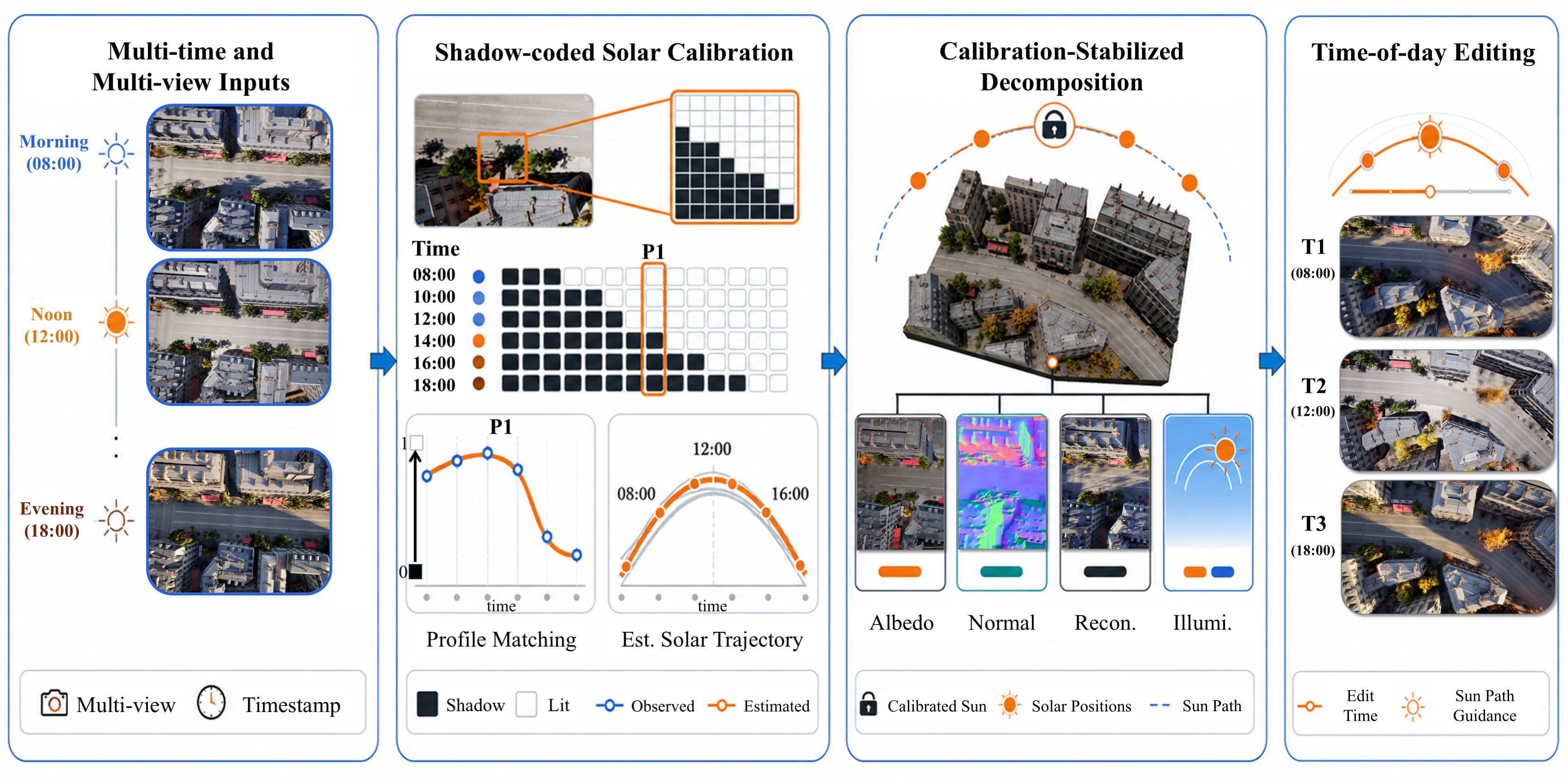}
\caption{The estimate-then-fix pipeline of \methodname{}. Matching albedo-invariant temporal profiles to geometry-derived shadow codes recovers a timestamp-constrained solar trajectory. With this trajectory fixed, multi-time captures jointly optimize shared 2DGS geometry and materials with session-specific illumination, enabling time-of-day editing.}
\label{fig:pipeline}
\end{figure*}

\noindent\textbf{Satellite and aerial reconstruction.}
Multi-date satellite methods render physical shadows from acquisition sun metadata while treating long-term scene change as a nuisance~\cite{derksen2021shadow,mari2022satnerf,mari2023multidate,seasonnerf2023}; some also decompose captured light into direct, ambient, and cast-shadow components~\cite{sundial2024}. Aerial reconstruction either retains captured appearance~\cite{turki2022meganeRF} or recovers reflectance for a single epoch using metadata and lit--shadow cues~\cite{song2024aerialalbedo,lin2023urbanir,philip2019multi}. Multi-traversal driving reconstructions likewise retain or implicitly encode captured illumination~\cite{tancik2022block,streetgaussians2024,drivinggaussian2024,ggs2025,luminancegs2025}. ADM-GS~\cite{admgs2026} separates traversal-invariant material without exposing a timestamp-conditioned sun. We instead use cross-time variation in repeated captures of a static scene to supervise solar calibration and time-conditioned rendering.

\noindent\textbf{Sun and reflectance from shadows.}
Estimating sun or reflectance from natural illumination is long-standing: prior work infers sun and sky from single images~\cite{lalonde2009natural,holdgeoffroy2017outdoor}, geo-temporal parameters from shadows~\cite{abrams2012heliometric,junejo2008geotemporal}, reflectance from illumination sequences~\cite{weiss2001intrinsic}, factored sun, sky, and shadow layers from outdoor time-lapse~\cite{sunkavalli2007factored}, and portrait geometry and reflectance using the moving sun as a light stage~\cite{wang2023sunstage}. Our contribution is their integration in repeated multi-view scenes: cross-time shadow codes calibrate a solar trajectory, and the selected trajectory is held fixed for Gaussian decomposition and relighting. Analytic daylight models~\cite{preetham1999daylight,hosek2012sky} and sun--sky fits~\cite{SOL-NeRF} provide the illumination models we constrain.

\section{Method}
\label{sec:method}

\methodname{} reconstructs a relightable scene from multi-time, multi-view captures using an estimate-then-fix pipeline (Figure~\ref{fig:pipeline}).
It estimates the solar trajectory with a shadow-coded solar calibration (S\textsuperscript{3}C) that uses albedo-invariant shadow cues, then holds the trajectory fixed while jointly recovering geometry, material, and per-session lighting.

\subsection{Shadow-Coded Solar Calibration}
\label{sec:m_calib}
\label{sec:m_inputs}

\noindent\textbf{Input and unknowns.} A capture comprises $N$ structure-from-motion (SfM)-calibrated images~\cite{schoenberger2016sfm} of one static outdoor scene, grouped into $T$ sessions. Each session is a short pass with an effectively fixed sun; its date $\delta_t$ and local clock time $\tau_t$ come from metadata. We assume a known gravity axis and a bounded latitude range but no GPS or sun directions. The unknowns are three global scalars $\boldsymbol\eta=(\theta,\phi,\Delta\tau)$: the scene's north yaw $\theta$ about the gravity axis, the latitude $\phi$, and a solar-time offset $\Delta\tau$ that absorbs longitude, time zone, and clock bias. We recover $\boldsymbol\eta$ from albedo-invariant shadow codes, report a reliability diagnostic, and then fix the estimate.

\noindent\textbf{Why calibrate the sun?} Relighting at a queried time requires each session's \emph{physical} sun, not one that merely reproduces the pixels. A flexible sky can absorb directional light, while moving shadows can be baked into the material; high reconstruction fidelity therefore does not imply an accurate sun (see \emph{Lighting Analysis} in the experiments). We instead constrain the shared trajectory with a cue independent of appearance: the cast-shadow pattern, which moves geometrically with the sun but not with the material.

\noindent\textbf{Model and estimation.} A point's observed color is its albedo $\boldsymbol\rho_i$ times the light it collects, $\mathbf O_{i,t}\propto\boldsymbol\rho_i(\mathbf E_t\,C_{i,t}(\boldsymbol\eta)+\text{sky}_t)$. Only the sun term depends on the trajectory, through the shadow code
\begin{equation}
\label{eq:shadowcode}
C_{i,t}(\boldsymbol\eta)=V_i(\mathbf s_t)\,[\mathbf n_i^{\top}\mathbf s_t]_+,
\end{equation}
where $V_i\in\{0,1\}$ is ray-traced sun visibility, $\mathbf n_i$ the surface normal, $\mathbf s_t(\boldsymbol\eta)$ the analytic sun direction, and $[\cdot]_+$ the clamped cosine, while $\mathbf E_t$ and the sky term are illumination nuisances. The sun direction follows an analytic solar-position model,
\begin{equation}
\label{eq:solar_trajectory}
\mathbf s_t(\boldsymbol\eta)=\mathbf R_{\mathrm{up}}(\theta)\,\mathrm{Sun}_{\mathrm{ENU}}(\phi,\delta_t,\tau_t+\Delta\tau),
\end{equation}
so the same $\boldsymbol\eta$ places all $T$ session suns in one shared solar-ephemeris family. Calibration is therefore a three-parameter fit over this analytic family rather than a search over $T$ free directions.

\noindent\textbf{Profile matching.} Because a point keeps one albedo across the day, centering its log-brightness over its sessions removes the session-invariant log-albedo offset. This yields an albedo-invariant temporal profile $\tilde{\mathbf o}_i$, while sun, sky, and residual session gain remain as nuisances (supplement). Calibration matches these profiles to the predicted codes (\emph{profile matching}, Figure~\ref{fig:pipeline}) in two robust stages to reduce dependence on individual shadow boundaries. A \emph{correlation selector} scans the bounded $(\theta,\phi,\Delta\tau)$ grid,
\begin{equation}
\label{eq:calibration}
\hat{\boldsymbol\eta}_{\mathrm{corr}}=\arg\max_{\boldsymbol\eta}
\frac{\sum_i w_i(\boldsymbol\eta)\,\operatorname{corr}\!\big(\tilde{\mathbf o}_i,\tilde{\mathbf c}_i(\boldsymbol\eta)\big)}
{\sum_i w_i(\boldsymbol\eta)},
\end{equation}
where $\tilde{\mathbf c}_i(\boldsymbol\eta)$ is the centered code and $w_i(\boldsymbol\eta)=\max_t C_{i,t}-\min_t C_{i,t}$ its temporal excitation. A \emph{structured refiner} then searches a local basin $\mathcal B$ by variable projection over the nuisance illumination,
\begin{equation}
\label{eq:structured_refiner}
\hat{\boldsymbol\eta}_{\mathrm{struct}}=\arg\min_{\boldsymbol\eta\in\mathcal B}\;
\min_{\boldsymbol\rho,\mathbf E,\mathbf L\ge 0}\;
\sum_{i,t}m_{i,t}\big\|\mathbf O_{i,t}-\hat{\mathbf O}_{i,t}(\boldsymbol\eta)\big\|_2^2,
\end{equation}
with $m_{i,t}$ the valid-observation mask and $\hat{\mathbf O}_{i,t}$ the diffuse image-formation model; $\mathbf L$ denotes nuisance ambient illumination. The refiner's $R^2$ is a fit-quality heuristic, not an angular-accuracy guarantee. $R^2\!\le\!0$ flags \textsc{low} confidence without rejecting the trajectory; poor fit may reflect weak shadow variation, geometry errors, or model mismatch. The \emph{estimated solar trajectory} $\{\mathbf s_t(\hat{\boldsymbol\eta})\}_{t=1}^{T}$ is then fixed for the decomposition, which reuses each point's excitation $w_i$ as an observability weight. The full image-formation model, point filters, and details are in the supplement.

\subsection{Calibration-Stabilized Decomposition}
\label{sec:m_decomp}

\noindent\textbf{Scene and lighting model.} With the solar trajectory fixed, we reconstruct the scene using a modified 2D Gaussian Splatting model~\cite{Huang2DGS2024}. Each Gaussian carries a diffuse albedo $\boldsymbol\rho_i$ shared across all sessions, a normal $\mathbf n_i$, a roughness $r_i$, and a per-Gaussian visibility transfer $\mathbf a_i$ defined below. A VGGT depth prior~\cite{wang2025vggt} and a normal prior stabilize the geometry. The illumination splits into \emph{direct-sun} and \emph{ambient-sky} terms, so the color of Gaussian $i$ in session $t$, before 2DGS compositing, is
\begin{equation}
\label{eq:full_render}
I^c_{i,t}=\rho^c_i\Big(\underbrace{E^c_t\,T_i(\mathbf s_t)}_{\text{direct sun}}+\underbrace{\tfrac1\pi\langle\mathbf a_i,\boldsymbol\beta^c_t\rangle}_{\text{occluded sky}}\Big)+\underbrace{\sigma_i\,E^c_t\,T_i(\mathbf s_t)}_{\text{sun highlight}},
\end{equation}
where $\mathbf s_t$ is the calibrated sun direction, $\mathbf E_t$ the sun intensity, $\boldsymbol\beta_t$ the sky, and $T_i$ the clamped directional sun transfer (Eq.~\eqref{eq:transfer}). The factor $\sigma_i$ describes a Blinn specular lobe parameterized by the learned roughness $r_i$ (metallic is fixed to zero; the supplement gives the full form). The specular term has a negligible effect in our ablation on these matte-dominated scenes.

\noindent\textbf{Sun and sky.} The sun direction $\mathbf s_t$ is taken from the calibrated trajectory (Eq.~\eqref{eq:solar_trajectory}) and never optimized; only its radiance $\mathbf E_t\in\mathbb R_+^3$ is free, with one value per session. Because the sky is band-limited, it cannot form a sharp solar disk; directional energy is therefore assigned to the explicit sun. Each session owns a low-order spherical-harmonic sky with coefficients $\boldsymbol\beta_t$. Its diffuse contribution is approximated by the SH inner product $\langle\mathbf a_i,\boldsymbol\beta^c_t\rangle$. This exactly integrates the unclamped SH expansion against the sky, but is only an approximation to integrating the pointwise-clamped transfer.

\begin{table*}[t]

\centering\small
\setlength{\tabcolsep}{1.5pt}

\providecommand{\best}[1]{\colorbox[HTML]{FFB5A3}{#1}}
\providecommand{\sbest}[1]{\colorbox[HTML]{FFE6B4}{#1}}
\providecommand{\tbest}[1]{\colorbox[HTML]{FFFFC8}{#1}}
\begin{tabular}{lccccccccccc}
\toprule
\multirow{2}{*}{Method} & \multirow{2}{*}{App.\ input} & \multicolumn{2}{c}{Novel-time} & \multicolumn{2}{c}{Novel-view} & \multicolumn{3}{c}{Albedo} & \multicolumn{1}{c}{Normal} & \multicolumn{2}{c}{Time} \\
\cmidrule(lr){3-4}\cmidrule(lr){5-6}\cmidrule(lr){7-9}\cmidrule(lr){10-10}\cmidrule(lr){11-12}
 & & PSNR$\uparrow$ & SSIM$\uparrow$ & PSNR$\uparrow$ & SSIM$\uparrow$ & PSNR$\uparrow$ & SSIM$\uparrow$ & LPIPS$\downarrow$ & MAE$^\circ\downarrow$ & train$\downarrow$ & fps$\uparrow$ \\
\midrule
GS-IR~\citeyearpar{liang2024gs} & -- & -- & -- & 15.65 & 0.664 & 16.14 & 0.510 & 0.465 & 30.9 & 38 & 78.8 \\
Relightable 3DGS~\citeyearpar{R3DG2023} & -- & -- & -- & 13.73 & 0.347 & 15.01 & 0.465 & 0.487 & 39.5 & 62 & 59.1 \\
ReCap~\citeyearpar{recap2025} & -- & -- & -- & 24.39 & \tbest{0.875} & \tbest{16.96} & 0.524 & \tbest{0.450} & 28.7 & 75 & 35.5 \\
NeRF-OSR~\citeyearpar{rudnev2022nerf} & left half & -- & -- & 15.29$^\dagger$ & 0.618$^\dagger$ & 15.78 & 0.516 & 0.455 & 54.2 & 174 & 0.03 \\
SOL-NeRF~\citeyearpar{SOL-NeRF} & left half & -- & -- & 18.53$^\dagger$ & 0.696$^\dagger$ & 15.76 & \tbest{0.529} & 0.461 & 36.1 & 157 & 0.05 \\
GaussianWild~\citeyearpar{zhang2024gaussianwild} & left half & -- & -- & 24.55$^\dagger$ & 0.811$^\dagger$ & -- & -- & -- & -- & 52 & 16.8 \\
WildGaussians~\citeyearpar{xu2024wild} & left half & -- & -- & \tbest{24.75$^\dagger$} & 0.818$^\dagger$ & -- & -- & -- & -- & 85 & 27.1 \\
LumiGauss~\citeyearpar{kaleta2025lumigauss} & interp. & \tbest{16.82} & \tbest{0.533} & 20.62 & 0.809 & 16.22 & 0.522 & 0.475 & \tbest{26.7} & 42 & 26.6 \\
\midrule
Ours (S\textsuperscript{3}C) & timestamp & \sbest{18.51} & \sbest{0.774} & \sbest{25.39} & \sbest{0.897} & \sbest{17.52} & \sbest{0.559} & \sbest{0.395} & \sbest{26.4} & 48 & 30.2 \\
Ours (GT sun) & timestamp & \best{18.62} & \best{0.779} & \best{25.63} & \best{0.903} & \best{17.85} & \best{0.569} & \best{0.360} & \best{26.3} & 48 & 30.2 \\
\bottomrule
\end{tabular}
\\[2pt]{\small $^\dagger$Fits appearance on the left half of the test view and is scored on the right half.}
\normalsize
\caption{Decomposition and relighting on the synthetic benchmark. Albedo metrics are per-channel scale-aligned; training time is reported in minutes per scene, and inference speed in frames per second. ``App.\ input'' denotes the appearance or illumination conditioning used at test time. ``--'' marks an unsupported output. Best results are highlighted as \colorbox[HTML]{FFB5A3}{first}, \colorbox[HTML]{FFE6B4}{second}, and \colorbox[HTML]{FFFFC8}{third}.}
\label{tab:synth_main}
\end{table*}

\begin{figure*}[t]
\centering
\includegraphics[width=\linewidth]{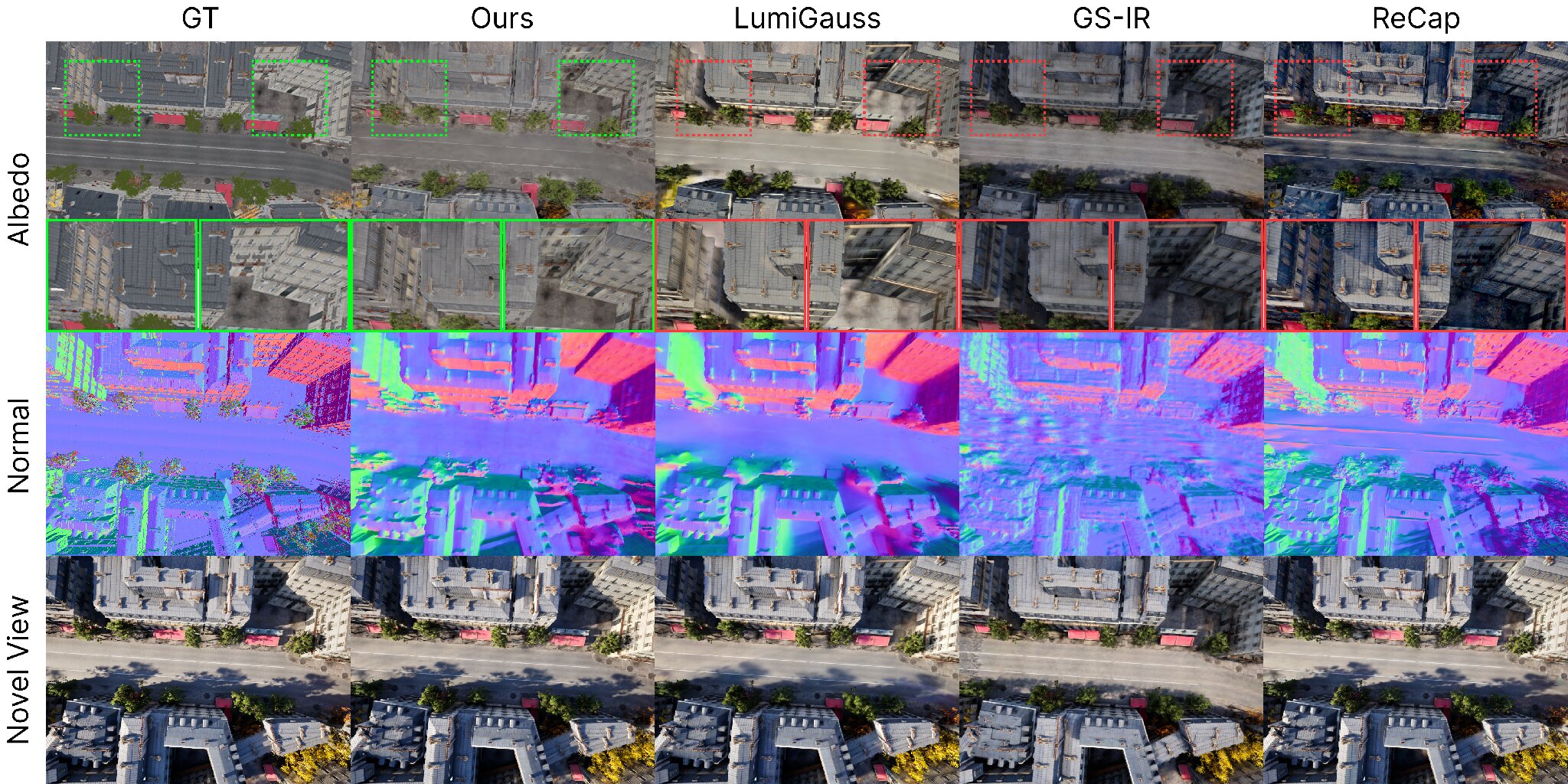}

\caption{Qualitative decomposition on a synthetic scene. Columns compare ground truth, \methodname{}, LumiGauss, GS-IR, and ReCap; rows show recovered albedo (with enlarged crops), surface normals, and novel-view reconstruction.}
\label{fig:mainqual}
\end{figure*}

\noindent\textbf{Per-Gaussian shadow transfer.} Sky occlusion uses a per-Gaussian low-order ($\ell\!\le\!2$, nine-coefficient) SH transfer $\mathbf a_i$. Direct sunlight uses coefficients $\mathbf a_i^{\mathrm{sun}}$ with the clamped response
\begin{equation}
\label{eq:transfer}
T_i(\boldsymbol\omega)=\mathrm{clamp}\big(\langle\mathbf a_i^{\mathrm{sun}},\mathbf Y(\boldsymbol\omega)\rangle,\,0,\,1\big)\;\approx\;V_i(\boldsymbol\omega)\,[\mathbf n_i^\top\boldsymbol\omega]_+.
\end{equation}
The sun reads a separate, higher-order transfer ($\ell\!\le\!4$) whose clamped response can complete a lit-to-shadow switch within one session gap, while the sky keeps the low-order ($\ell\!\le\!2$) coefficients $\mathbf a_i$. A consistency term and a one-sided shadow term~\cite{kaleta2025lumigauss,du2024gs} pull $T_i$ toward the open-sky cosine and let it decrease only under occlusion, so the transfer learns a differentiable, mesh-free soft shadow. The sun-intensity, SH-sky, and regularizer details are in the supplement.

\noindent\textbf{Virtual-sun shape distillation.} The sessions supervise the transfer only at $T$ discrete sun directions, so evaluating it between sessions would blend the two observed states instead of moving the shadow. We therefore treat a cast shadow as a constant-depth \emph{shape} and distill its motion into the transfer: a virtual direction $\mathbf s^{\ast}$ sampled between two session suns is supervised toward the shape interpolation of the two bracketing shadow states, whose boundary slides along the sun-motion direction $\mathbf p_a-\mathbf p_b$ (with $\mathbf p=\mathbf s_{xy}/s_z$) by the tan-space fraction of $\mathbf s^{\ast}$; a binarization prior additionally pushes the session states themselves toward constant-depth binary shapes. The tan-space slide is exact for shadows cast on locally planar receivers and approximate otherwise, for example on facades or when the occluder silhouette changes; such regions are excluded from the distillation supervision (supplement). After training, re-evaluating $T_i$ at any queried sun yields a single full-depth shadow whose boundary moves continuously with time, with no geometric visibility computation at inference.

\noindent\textbf{Cross-time decomposition objective.} Holding the sun trajectory fixed, we jointly optimize geometry, material, and per-session lighting to reproduce every session's image, sharing one albedo across sessions so that shadows are explained by lighting. The loss is
\begin{equation}
\label{eq:decomp_objective}
\mathcal L=\mathcal L_{\mathrm{rgb}}+\lambda_n\mathcal L_{\mathrm{normal}}+\lambda_d\mathcal L_{\mathrm{depth}}+\lambda_a\mathcal L_{\mathrm{alb}}+\mathcal L_{\mathrm{reg}}.
\end{equation}
$\mathcal L_{\mathrm{rgb}}$ is an $\ell_1$--SSIM loss between the tone-mapped render and the observed image. $\mathcal L_{\mathrm{normal}}$ and $\mathcal L_{\mathrm{depth}}$ apply the geometry priors above. $\mathcal L_{\mathrm{alb}}$ is the cross-time de-baking term: it divides each observation by its rendered shading to form a per-session reflectance estimate and pulls the shared albedo $\boldsymbol\rho_i$ toward that estimate. It down-weights shadowed, weakly lit, and clipped pixels, so sessions in which a surface is sunlit can correct its estimate when it is shadowed elsewhere. $\mathcal L_{\mathrm{reg}}$ collects the transfer regularizers of Eq.~\eqref{eq:transfer} and standard 2DGS geometric and light-smoothness terms.

\noindent\textbf{Novel-time rendering.} For a queried date and clock time $(\delta_\star,\tau_\star)$ within the captured span, the calibrated trajectory (Eq.~\eqref{eq:solar_trajectory}) gives the sun direction $\mathbf s_\star=\mathbf s(\hat{\boldsymbol\eta};\delta_\star,\tau_\star)$, while geometry, material, and the transfer $\mathbf a_i$ remain fixed. The lighting is linearly interpolated from the two temporally adjacent sessions $a$ and $b$. With weight $\alpha\in[0,1]$, $\mathbf E_\star=(1-\alpha)\mathbf E_a+\alpha\mathbf E_b$ and $\boldsymbol\beta_\star=(1-\alpha)\boldsymbol\beta_a+\alpha\boldsymbol\beta_b$. We then render Eq.~\eqref{eq:full_render} at $(\mathbf s_\star,\mathbf E_\star,\boldsymbol\beta_\star)$, re-evaluating the distilled transfer $T_i(\mathbf s_\star)$. The query sets only the solar direction and interpolates within the observed light span (Figure~\ref{fig:teaser} and Figure~\ref{fig:noveltime}).

\section{Experiments}
\label{sec:experiments}

We evaluate decomposition, solar calibration, held-out-time rendering, and the main design choices. Additional protocols and results are in the supplement.

\noindent\textbf{Datasets and protocol.} We evaluate on two quantitative benchmarks; their splits are detailed in the supplement. Our \emph{synthetic} benchmark contains four scenes (three aerial and one urban) rendered under a physically based sky at hourly times from 08:00 to 18:00, with shared camera poses and ground-truth albedo, normals, depth, and sun. From \emph{UAVLight}~\cite{uavlight2025} we use six real aerial scenes with six to eleven times of day and sun metadata. We use two protocols. \emph{Novel-view} training uses all times of day and scores held-out views. \emph{Novel-time} withholds an entire session and renders it from its timestamp, which determines the solar direction, with non-solar illumination interpolated from temporally adjacent sessions, given the target camera poses. GT suns were used only for scoring, except in explicitly marked GT-sun rows.

\noindent\textbf{Baselines.} We compare three groups. Relighting and inverse-rendering methods expose albedo and explicit lighting: LumiGauss~\cite{kaleta2025lumigauss}, NeRF-OSR~\cite{rudnev2022nerf}, and SOL-NeRF~\cite{SOL-NeRF} target outdoor scenes, while GS-IR~\cite{liang2024gs}, Relightable~3D~Gaussians~\cite{R3DG2023}, and ReCap~\cite{recap2025} are general references. In-the-wild methods GaussianWild~\cite{zhang2024gaussianwild} and WildGaussians~\cite{xu2024wild} fit a per-image appearance code and expose no decomposition. Two variants of \methodname{} differ only in the training-time sun: our default S\textsuperscript{3}C calibration and the ground-truth sun when metadata provides it; a free per-session sun serves as an ablation (Table~\ref{tab:ablation}). Methods marked $\dagger$ in Table~\ref{tab:synth_main} fit appearance on the left half of each test view and are scored on the right half, so they observe test-time pixels that \methodname{} never reads, making our timestamp-only protocol the stricter one. Baseline comparability and outdoor methods without released code (GaRe, ROSGS) are in the supplement.

\subsection{Decomposition and Relighting}
\label{sec:exp_synth}

A clean decomposition is central to relighting quality, so we built the synthetic benchmark with per-pixel ground-truth albedo and normals to evaluate it directly. Table~\ref{tab:synth_main} shows that \methodname{} outperforms the evaluated baselines. The inverse-rendering methods (GS-IR, ReCap, and Relightable~3DGS) retain cast-shadow residuals in albedo, while the in-the-wild methods (GaussianWild and WildGaussians) render well but encode illumination in a per-image appearance code. \methodname{} computes the sun direction from a queried timestamp through its calibrated physical trajectory, whereas LumiGauss interpolates session lighting. Consistent with these quantitative results, Figure~\ref{fig:mainqual} shows that the calibrated sun yields the cleanest albedo and marginally better normals. Because the real UAVLight scenes provide no ground-truth materials or normals, we evaluated only image fidelity; \methodname{} leads the novel-view and novel-time columns of Table~\ref{tab:uav_nvs}.

\begin{figure}[t]
\centering
\includegraphics[width=\linewidth]{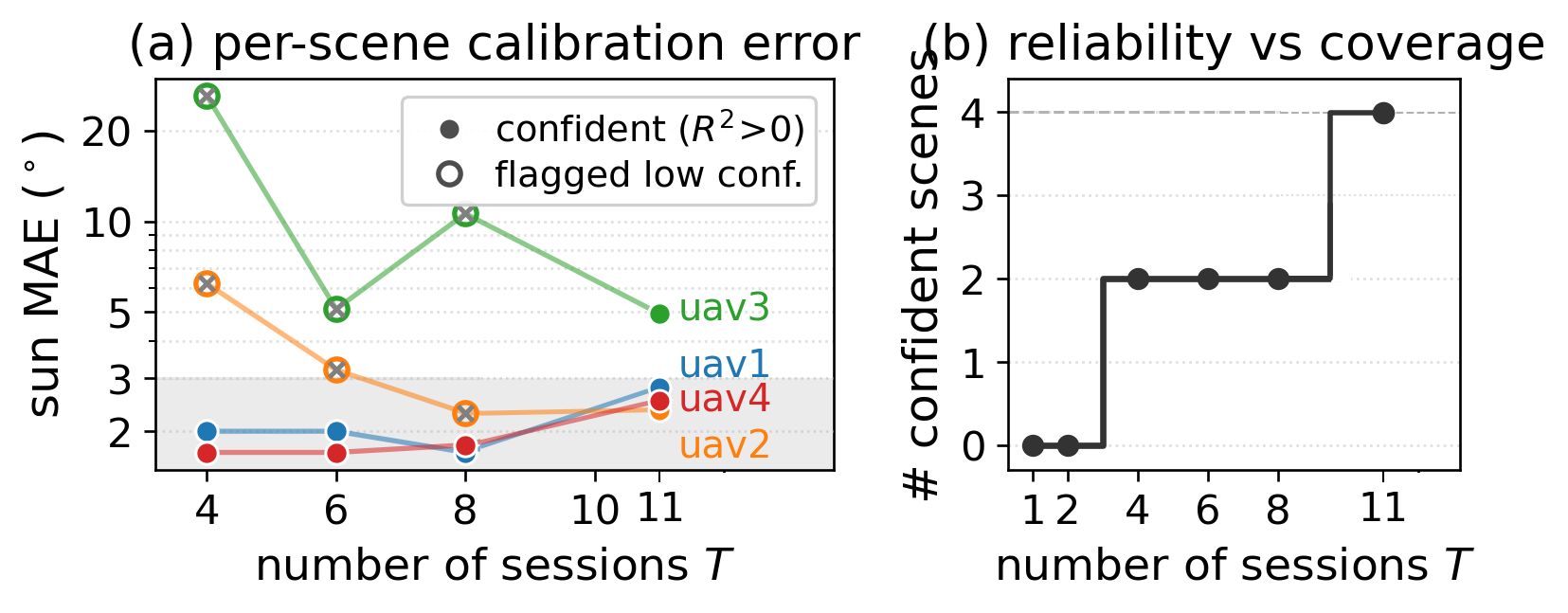}
\caption{More observed sessions make calibration more reliable. Under uniform session sub-sampling, per-scene errors vary and low-confidence estimates can be inaccurate (a), while the number of confident scenes rises monotonically (b). Filled markers indicate confident calibrations ($R^2\!>\!0$); hollow markers indicate \textsc{low}-confidence cases ($R^2\!\le\!0$).}
\label{fig:sessions}
\end{figure}

\begin{figure}[t]
\centering
\includegraphics[width=\linewidth]{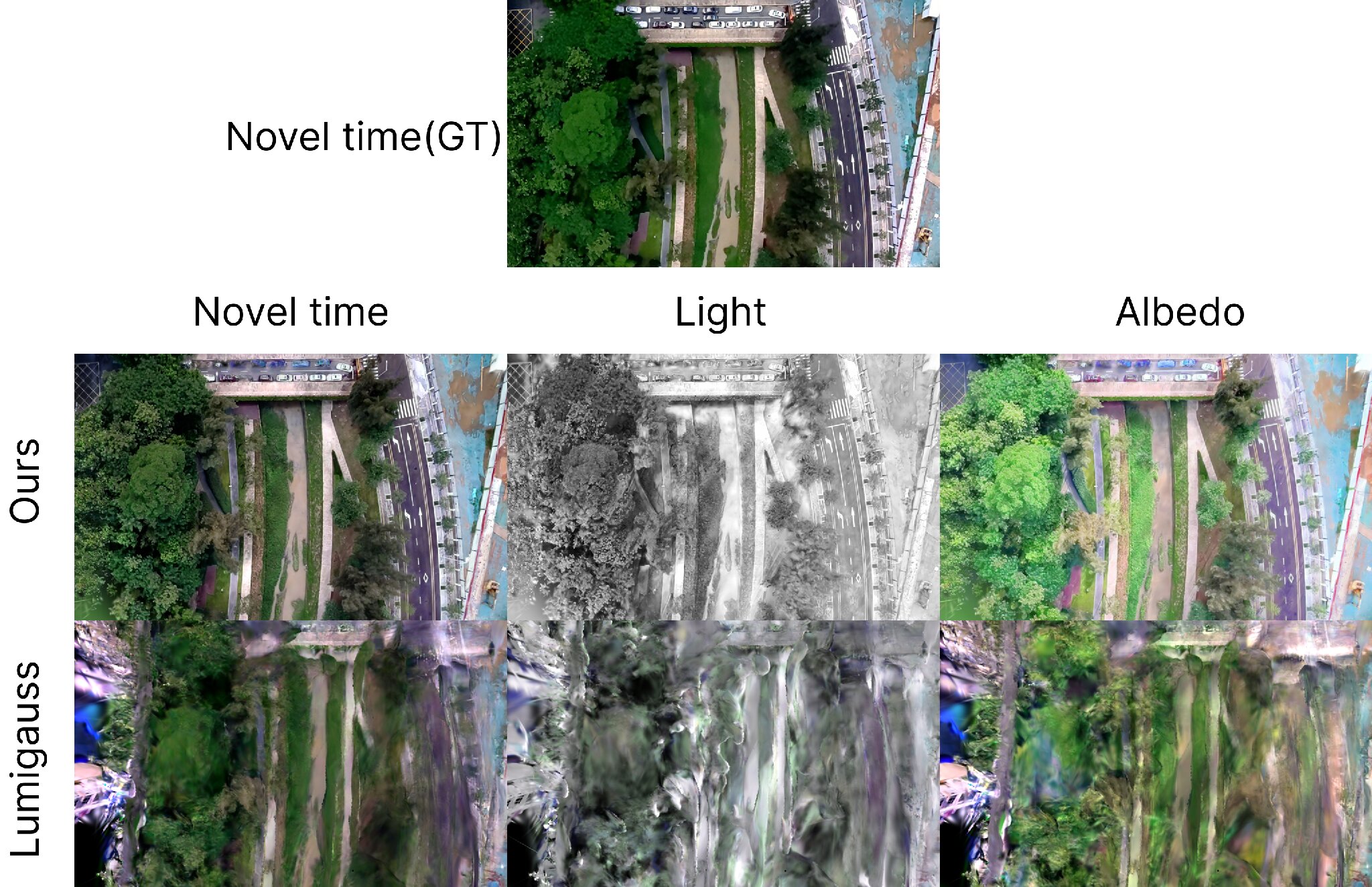}
\caption{Novel-time relighting and decomposition on a held-out UAVLight session.}
\label{fig:heldout}
\end{figure}

\begin{figure*}[t]
\centering
\includegraphics[width=\linewidth]{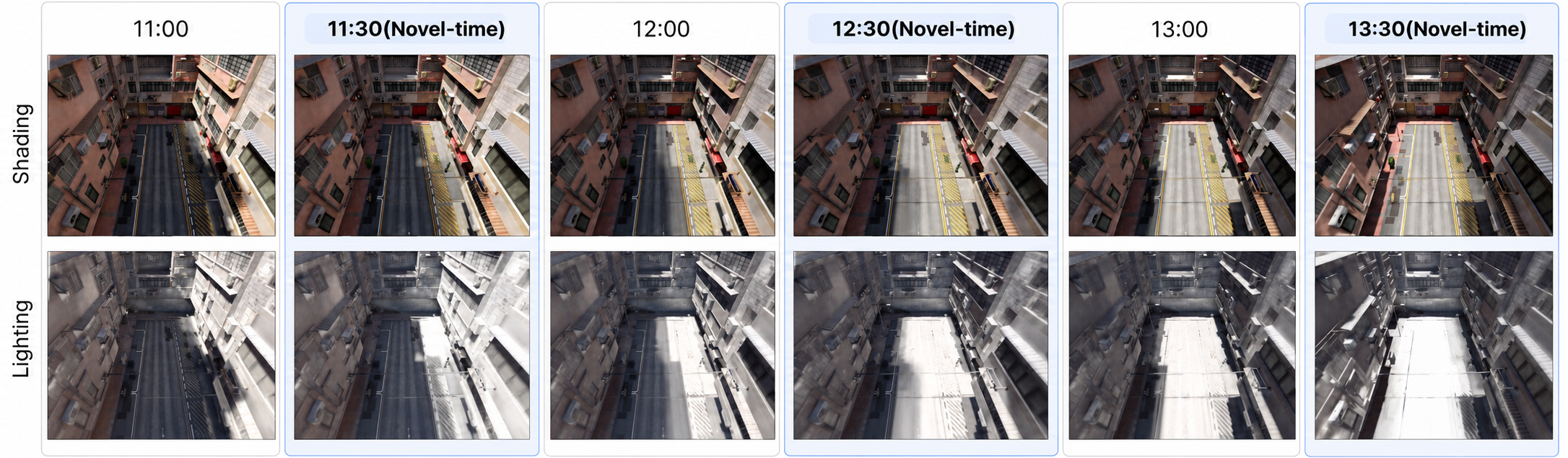}
\caption{Continuous novel-time relighting. We synthesize shading (top) and lighting (bottom) at unseen intermediate timestamps (bold). Cast shadows slide continuously between the observed times while scene geometry and albedo stay fixed.}
\label{fig:noveltime}
\end{figure*}

\subsection{Lighting Analysis}
\label{sec:exp_calib}

An explicit, physically indexed sun is central to relighting, yet fitting pixels alone cannot identify it. In Table~\ref{tab:ablation}, freeing the per-session sun matches the novel-view fidelity of the full model while placing the sun 52.4 degrees from the physical direction and costing 2.2\,dB of albedo accuracy: reconstruction quality is insensitive to the sun, so the sun must be supplied by metadata or recovered by calibration rather than fitted to the images. Table~\ref{tab:calib} shows that one system supports both sources. When sun-direction or GPS metadata is known, training with the ground-truth sun performs best and defines the upper bound. Without this metadata, our default S\textsuperscript{3}C calibration recovers the sun from shadow motion alone and remains within a fraction of a decibel of that bound. Figure~\ref{fig:sessions} relates temporal coverage to calibration quality: confident calibration first appears with four observed sessions, and all scenes become confident with the full capture. Thus, additional observed times increase the number of reliably calibrated scenes, although errors for low-confidence scenes need not decrease monotonically.

\begin{table}[t]

\centering\small
\setlength{\tabcolsep}{3pt}

\begin{tabular}{lcccc}
\toprule
& \multicolumn{2}{c}{UAVLight (real)} & \multicolumn{2}{c}{Synthetic} \\
\cmidrule(lr){2-3}\cmidrule(lr){4-5}
Sun source & Sun$^\circ\downarrow$ & PSNR$\uparrow$ & Sun$^\circ\downarrow$ & PSNR$\uparrow$ \\
\midrule
Ours (S\textsuperscript{3}C) & 7.2 & 24.29 & 3.1 & 25.39 \\
Ours (GT sun) & 0 & 24.67 & 0 & 25.63 \\
\bottomrule
\end{tabular}
\normalsize
\caption{Solar calibration and novel-view fidelity. Both rows use \methodname{} with either calibrated (S\textsuperscript{3}C) or ground-truth (GT) sun directions. Sun$^\circ$ denotes mean per-session angular error; PSNR measures novel-view fidelity.}
\label{tab:calib}
\end{table}

\begin{table}[t]

\centering\small
\setlength{\tabcolsep}{3pt}

\begin{tabular}{lcccc}
\toprule
& \multicolumn{2}{c}{Novel-view} & \multicolumn{2}{c}{Novel-time} \\
\cmidrule(lr){2-3}\cmidrule(lr){4-5}
Method & PSNR$\uparrow$ & SSIM$\uparrow$ & PSNR$\uparrow$ & SSIM$\uparrow$ \\
\midrule
WildGaussians~\citeyearpar{xu2024wild} & 21.39 & 0.773 & -- & -- \\
ReCap~\citeyearpar{recap2025} & 23.12 & 0.764 & -- & -- \\
LumiGauss~\citeyearpar{kaleta2025lumigauss} & 22.88 & 0.735 & 15.05 & 0.496 \\
\midrule
Ours (S\textsuperscript{3}C) & \textbf{24.29} & \textbf{0.802} & \textbf{17.81} & \textbf{0.566} \\
\bottomrule
\end{tabular}
\normalsize
\caption{Novel-view and novel-time fidelity on UAVLight (six real scenes, official splits, dynamic-masked metrics). ``--'': the method's lighting is not indexed by time, so a novel-time query is undefined.}
\label{tab:uav_nvs}
\end{table}

\subsection{Novel-Time Relighting}
\label{sec:exp_uav}

We evaluate fully held-out sessions on both benchmarks using the protocol above. LumiGauss provides a timestamp-conditioned comparison by interpolating session lighting; methods with a single illumination or per-image appearance codes do not define this query. Our calibrated trajectory determines the solar direction, while sun and sky intensities are interpolated between sessions. Re-evaluating the shadow transfer at the queried sun supports moving shadows. \methodname{} outperforms LumiGauss on both benchmarks (Tables~\ref{tab:synth_main} and~\ref{tab:uav_nvs}; Figure~\ref{fig:heldout} and Figure~\ref{fig:noveltime}).

\subsection{Ablation and Observability}
\label{sec:exp_ablation}

Table~\ref{tab:ablation} ablates the design on the synthetic scenes, with the sun fixed to our calibrated estimate except in the free-sun control. Freeing the per-session sun preserves novel-view fidelity but breaks the physical sun and the decomposition, as analyzed in the lighting analysis above. Removing the direct-sun term costs 4.8\,dB of fidelity and 0.9\,dB of albedo, so the explicit sun cannot be absorbed by the sky. The normal and depth priors act mainly on albedo and fidelity, contributing 0.34 and 0.09\,dB of albedo and 0.51 and 0.15\,dB of fidelity while leaving normal error nearly unchanged, and the specular term is negligible for these matte-dominated scenes.

\begin{table}[t]

\centering\small
\setlength{\tabcolsep}{3pt}

\begin{tabular}{lccccc}
\toprule
Variant & Sun$^\circ\downarrow$ & Alb.$\uparrow$ & Norm.$^\circ\downarrow$ & NV$\uparrow$ & NT$\uparrow$ \\
\midrule
Free per-session sun & 52.4 & 15.32 & 35.8 & 25.36 & -- \\
No normal prior & 3.1 & 17.18 & 26.6 & 24.88 & 18.44 \\
No depth prior & 3.1 & 17.43 & 26.5 & 25.24 & 18.41 \\
No specular term & 3.1 & 17.50 & 26.5 & 25.36 & 18.48 \\
No direct sun & -- & 16.60 & 26.5 & 20.55 & 15.98 \\
Full \methodname{} & 3.1 & 17.52 & 26.4 & 25.39 & 18.51 \\
\bottomrule
\end{tabular}
\normalsize
\caption{Ablation on the synthetic scenes; the sun is calibrated and fixed except in the free-sun row. Alb., NV, and NT report albedo, novel-view, and novel-time PSNR; Norm. is normal angular MAE; a free sun defines no trajectory, so its novel-time query is undefined.}
\label{tab:ablation}
\end{table}

\section{Conclusion and Limitations}
\label{sec:conclusion}
\label{sec:limitations}
We presented \methodname{}, which estimates a timestamp-constrained solar trajectory from multi-time shadow motion and fixes it for decomposition and relighting. Calibration depends on geometry and shadow variation; its confidence flag measures fit quality, not angular accuracy. The model assumes static surfaces, shared albedo, radiometrically consistent captures, known gravity, and a bounded latitude range. It omits interreflections and trains on tone-mapped images. Distilled shadows approximate visibility under the stated receiver and interpolation restrictions; whole-image metrics do not directly validate boundary accuracy. Held-out real sessions provide quantitative evaluation, while edits at uncaptured times remain qualitative. Novel-time queries interpolate observed illumination and do not predict weather.

\section*{Acknowledgments}
This work was supported by the Guangdong Basic and Applied Basic Research Foundation (No. 2026A1515011138) and by Meituan Academy of Robotics Shenzhen.

\bibliography{references}

\end{document}